\documentclass[11pt,letterpaper]{article}
\usepackage[T1]{fontenc}
\usepackage[utf8]{inputenc}
\usepackage[margin=1in]{geometry}
\usepackage{lmodern}
\usepackage{amsmath,amssymb,graphicx,booktabs}
\usepackage[numbers,sort&compress]{natbib}
\usepackage{algorithm}
\usepackage{algpseudocode,multirow,tcolorbox,tabularx}
\algrenewcommand\algorithmicrequire{\textbf{Input:}}
\algrenewcommand\algorithmicensure{\textbf{Output:}}
\newsavebox{\tablebox}
\newcommand{\fitwidth}[1]{\sbox{\tablebox}{#1}\ifdim\wd\tablebox>\linewidth\resizebox{\linewidth}{!}{\usebox{\tablebox}}\else\usebox{\tablebox}\fi}
\usepackage[hidelinks]{hyperref}
\date{}
\title{IB-Mixer: Information Bottleneck Guided Model Composition for Text-Driven Human Interaction Motion Generation}
\author{Mingkang Ma \quad Jianfu Zhang \quad Liqing Zhang \quad Yiyi Zhang\\[3pt]
\small School of Computer Science, Shanghai Jiao Tong University, Shanghai, China}
\begin{document}
\maketitle
\begin{abstract}
A two-person motion prompt can describe an individual action precisely while leaving the shared interaction vague. A generator that follows the shared caption may then omit an action specified for one person. IB-Mixer addresses this problem when composing individual-motion and interaction-motion diffusion models. Two variational encoders compress the predictions of the frozen models into text-aware features. A learned mixer uses these features to weight the original motion predictions at each active denoising step. We evaluate cue retention by holding the person-level captions fixed and progressively removing detail from the interaction caption. Across 100 InterHuman-derived prompt groups at four weakened levels, pooled Individual Alignment rises from 0.391 to 0.506 and Overall Alignment from 0.212 to 0.282 relative to MixerMDM. On the full InterHuman/HumanML3D protocol, Overall Alignment rises from 0.335 to 0.348. With DDIM50 sampling on one RTX 4090, latency increases from 4.18 to 4.56 s.
\end{abstract}
\section{Introduction}

Text-driven human interaction generation has a simple but consequential prompt-quality problem. A user may write detailed person-level instructions such as ``Person~1 kicks forward'' and ``Person~2 blocks,'' while the interaction-level sentence says only ``two people are boxing'' or even a weakly compatible scene-level description. In this setting, the decisive motion cue is present, but it is not carried equally by all text sources. The generator must therefore arbitrate: it must decide when the detailed person-level text should override a vague or mismatched interaction sentence.

Compositional diffusion methods are a natural fit for two-person generation~\cite{mdm2023,motiondiffuse2024,mld2023}. Rather than training a single interaction model from scratch, they combine an individual-motion prior with an interaction-motion prior during denoising, enabling the generator to balance local motion realism and cross-person coordination. MixerMDM~\cite{mixermdm2025} is a strong representative design that learns denoising-time mixing weights between the two branches. However, this mechanism can be brittle under the prompt-quality phenomenon above: the mixer operates on raw, high-dimensional motion features, where the semantic evidence needed for arbitration is entangled with redundant motion variation. As a result, a vague global interaction sentence can still dominate the composition and overwrite localized person-level cues.

We argue that the failure is a representational limitation of the mixing mechanism rather than a lack of either motion prior. The mixer should rely on compact cues that preserve the semantics needed for composition while suppressing nuisance variation irrelevant to the person-vs.-interaction decision, which is well aligned with the information bottleneck principle \cite{ib1999,vib2017}. Motivated by this observation, we introduce \textbf{IB-Mixer}, an information-bottleneck-guided composition framework for text-driven human interaction motion generation. IB-Mixer learns compact, text-aware representations for the individual and interaction motion streams and uses these bottlenecked features, rather than raw motion predictions, to predict denoising-time mixing weights. In this way, the bottleneck regularizes the composition decision while preserving the motion-space outputs of the underlying diffusion models.

\begin{figure}[!htb]
    \centering
    \includegraphics[width=\linewidth,height=.38\textheight,keepaspectratio]{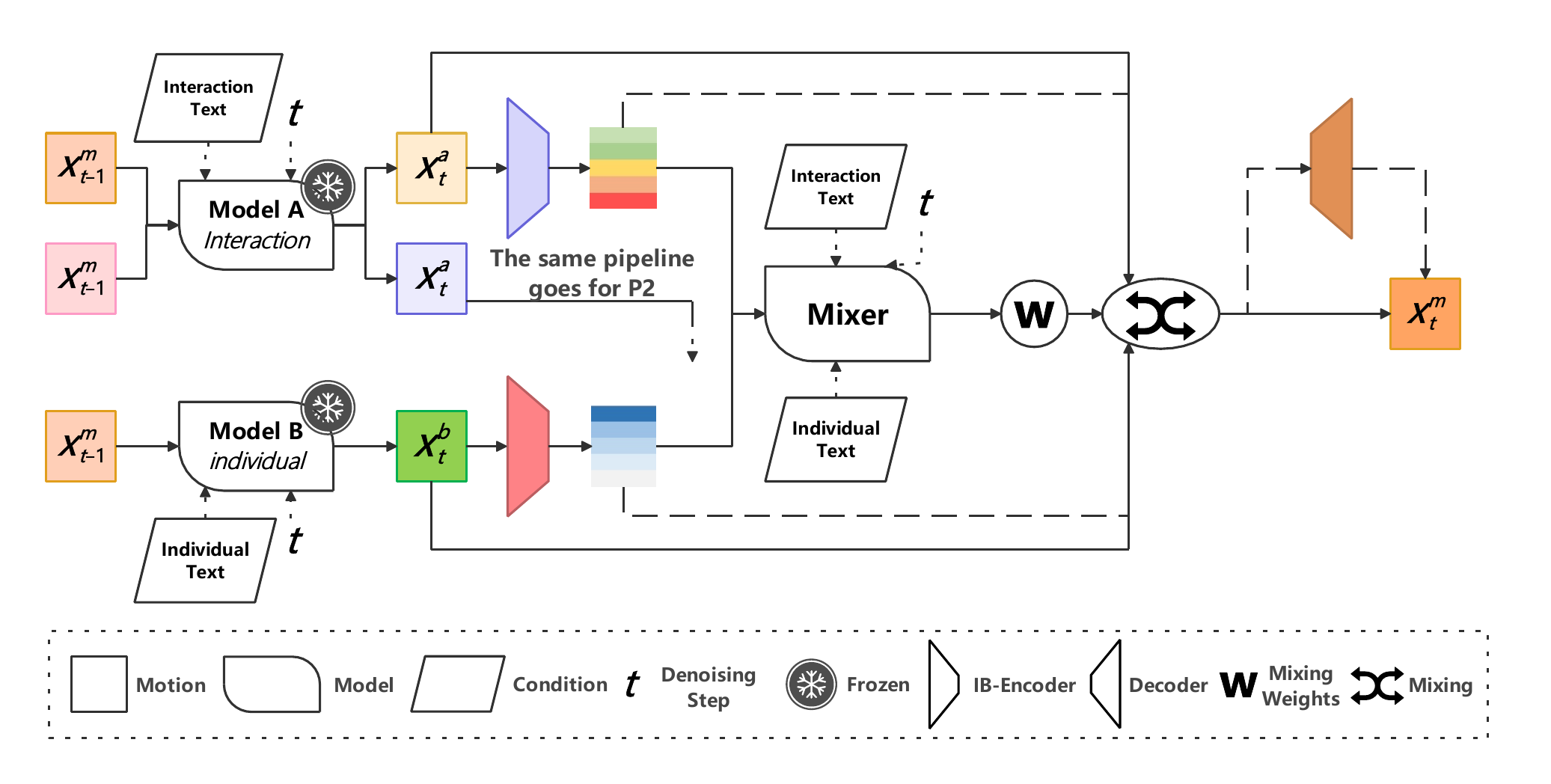}
    \caption{Overview of IB-Mixer. At denoising step $t$, the individual- and interaction-motion diffusion models produce candidate motions for each person. Frozen IB encoders map them into compact latents, and the mixer predicts person-specific weights from the bottlenecked representations and text conditions. The \emph{motion-space} variant applies weights to original motion predictions; the \emph{decoder} variant reconstructs motion from the mixed latent.}
    \label{fig:pipeline}
\end{figure}

We test whether weak interaction text exposes a raw-feature mixing failure, whether bottlenecked mixing better preserves person-level cues, and whether the same intervention remains useful beyond the constructed probe. The targeted setting shows the clearest effect: across four weak-interaction levels built from 100 InterHuman-derived prompt groups, IB-Mixer improves MixerMDM by +29.4\% in Individual Alignment and +33.1\% in Overall Alignment, while also improving Overall Alignment by +3.9\% under the standard InterHuman/HumanML3D protocol.

Our contributions are summarized as follows:
\begin{itemize}
    \item \textbf{Five-Level Prompt-Degradation Benchmark}, which weakens interaction-level text while keeping person-level captions fixed to test whether local cues survive underspecified global descriptions.
    \item \textbf{Cue-aware evaluation protocol}, including Cue Evidence and Conflict Arbitration Score for targeted evaluation beyond aggregate text-motion retrieval scores.
    \item \textbf{IB-Mixer}, an information-bottleneck composition framework that compresses each motion stream and predicts blending weights from bottlenecked representations.
    \item \textbf{Performance gains} showing that IB-guided mixing improves the weak-interaction setting and alignment on standard and external benchmarks.

\end{itemize}

\section{Related Work}

\subsection{Human Motion Generation}
Text-conditioned human motion generation has progressed from recurrent, adversarial, and variational models to contrastive representations and diffusion generators \cite{lang2pose2019,action2motion2020,temos2022,tm2t2022,motionclip2022b,mdm2023,motiondiffuse2024,mld2023}. Recent systems improve fidelity and controllability through latent diffusion, tokenization, retrieval, fine-grained conditioning, and whole-body modeling \cite{t2mgpt2023,motiongpt2023,remodiffuse2023,finemogen2023,momask2024,humantomato2024}. These advances establish strong single-person priors, but they do not by themselves decide how multiple textual sources should be weighted in two-person interaction generation.

\subsection{Human Interaction Motion Generation}
Two-person generation must preserve individual naturalness while enforcing cross-person coordination \cite{intergen2024,in2in2024}. Existing methods use joint interaction transformers, cross-person attention, role-aware conditioning, masked modeling, hierarchical variational generation, retrieval, or unified interaction text conditioning \cite{intergen2024,roleaware2023,intermask2025,dhvae2026,digitallife2024,text2interact2025}. Compositional methods reuse trained experts: PriorMDM combines independent diffusion models with a coordination network \cite{commdm2024}, while MixerMDM predicts denoising-time blending weights \cite{mixermdm2025}. These works mainly assume that the interaction text is a reliable global condition. Our focus is complementary: when person-level and interaction-level captions differ in specificity, the model must arbitrate between them rather than simply maximize aggregate alignment.

\subsection{Diffusion Model Composition}
Diffusion composition combines complementary conditional experts without retraining all components jointly \cite{composablediffusion2022}, building on DDPM/DDIM sampling and guidance \cite{ddpm2020,improvedddpm2021,ddim2021,cfg2022}. PriorMDM and MixerMDM instantiate this idea for motion \cite{commdm2024,mixermdm2025}; we keep the setting but replace raw-feature mixing with bottlenecked, text-aware cues. This makes the comparison deliberately narrow: the diffusion priors, sampling process, and training target remain close to MixerMDM, so improvements are attributable to the representation used for composition.

\subsection{Information Bottleneck}

The Information Bottleneck principle learns compact representations that preserve target-relevant information while suppressing nuisance variation \cite{ib1999,vib2017}; related methods include $\beta$-VAE and Information Dropout \cite{betavae2017,infodropout2018}. This matches mixer design: the gate needs evidence for balancing individual- and interaction-motion priors, not every detail of the raw prediction.

\section{Method}

IB-Mixer intervenes only on the mixing mechanism of compositional diffusion. The individual and interaction denoisers stay intact; only the representation used to decide branch weights changes. This isolates our hypothesis: a compact text-aware bottleneck makes mixing more reliable when raw motion features entangle semantic cues with nuisance variation.
This design choice is important for the causal interpretation of the experiments. IB-Mixer does not introduce a new motion prior, a new text encoder, or a new sampling schedule; it changes the information available to the mixer when deciding how much each frozen branch should contribute.

\subsection{IB-VAE Encoders}
\label{sec:ib_vae}

We consider a compositional diffusion setting with two frozen denoisers: an individual-motion model $\mathcal{M}_1$ conditioned on person-level text $c_1$ and an interaction-motion model $\mathcal{M}_2$ conditioned on interaction-level text $c_2$. Their predictions $\hat{\boldsymbol{\epsilon}}_1, \hat{\boldsymbol{\epsilon}}_2 \in \mathbb{R}^{T\times D}$ are blended by a mixer into the final motion estimate. Raw $T\times D$ predictions entangle composition-relevant cues with nuisance variation, leaving the mixing decision without a principled abstraction layer.

The information bottleneck (IB) principle~\cite{ib1999,vib2017} provides this abstraction by retaining information predictive of a target signal while discarding the rest. We instantiate it with two variational encoders that transform raw motion predictions into compact, text-aware latents for gating.
Because the individual and interaction branches are trained on different sources, their raw predictions may encode different nuisance factors such as scale, phase, or local pose artifacts. Compressing each stream before gating encourages the mixer to compare semantically relevant evidence rather than react to these branch-specific residuals.

\paragraph{Architecture}
We use two bottleneck encoders, one per stream. Each is a lightweight per-timestep variational network: a framewise MLP extracts local motion features, a temporal block adds short-range context, and two heads predict $(\mu_t,\log \sigma_t^2)$ for latent $z_t$. During pretraining, a lightweight decoder reconstructs motion while the latent is regularized by the IB and text-alignment terms in Equation~\ref{eq:IB}; text embeddings are obtained from a frozen CLIP encoder~\cite{clip2021}.

\paragraph{Training objective}
We add a text-conditioning term to the standard IB objective to encourage semantic consistency with the input descriptions:
\begin{equation}
\label{eq:IB}
\mathcal{L} = \mathcal{L}_{recon} + \beta \mathcal{L}_{KL} + \gamma \mathcal{L}_{text}.
\end{equation}

Here, $\beta$ controls compression strength and $\gamma$ balances motion fidelity with text consistency.

\subsection{IB-Mixing Framework}

With the compressed representations $\mathbf{z}_1, \mathbf{z}_2 \in \mathbb{R}^{T \times d}$, the IB-Mixer $\mathcal{F}_{\mathrm{IB}}$ computes mixing weights in the bottleneck space:
\begin{equation}
    \mathbf{w} = \mathcal{F}_{\mathrm{IB}}([\mathbf{z}_1^{(1)}; \mathbf{z}_1^{(2)}; \mathbf{z}_2^{(1)}; \mathbf{z}_2^{(2)}]).
\end{equation}
Mixing is activated only when $t<K$, so the parameter $K$ controls when, during denoising, the IB mixer starts to intervene.

We investigate two variants for producing the mixed output:

\textbf{Decoder variant.} The mixing weights are applied in the compressed latent space, and the mixed representation is decoded back to the motion space via a shared decoder $\mathcal{D}$:
\begin{equation}
    \hat{\boldsymbol{\epsilon}} = \mathcal{D}\!\left(\mathbf{w} \odot \mathbf{z}_1 + (1 - \mathbf{w}) \odot \mathbf{z}_2\right).
\end{equation}
This variant places motion reconstruction burden on the latent space.

\textbf{Motion-space variant.} The compressed representations are used only to compute the mixing weights, which are then applied to the original high-dimensional motion predictions:
\begin{equation}
    \hat{\boldsymbol{\epsilon}} = \mathbf{w} \odot \hat{\boldsymbol{\epsilon}}_1 + (1 - \mathbf{w}) \odot \hat{\boldsymbol{\epsilon}}_2.
\end{equation}
This decouples weight prediction from reconstruction, so the bottleneck constrains the decision rather than the final motion signal.

In both variants, the mixer operates on a \textbf{compressed semantic latent} rather than the full motion signal. We use the motion-space variant as IB-Mixer and retain the decoder variant as a diagnostic ablation.
The distinction is central to our final design. The bottleneck is intended to regularize the \emph{choice} between branches, not to serve as a lossy motion generator. Therefore, the motion-space variant keeps high-frequency motion details in the original diffusion predictions while using compressed latents only where abstraction is useful: in the mixing decision.

\subsection{Cue-Aware Prompt-Degradation Protocol}
\label{sec:prompt_degradation}

Standard text-to-motion benchmarks mainly measure aggregate alignment and do not directly test whether a decisive person-level cue survives underspecified interaction text. This matters for interaction generation because person-level and interaction-level text may carry unequally informative constraints; a model can score reasonably while assigning the local cue to the wrong person.

We design two protocols for this failure mode.

\subsubsection{Five-Level Prompt-Degradation Benchmark.} Each item contains one interaction text and two individual texts. Only one person, $p^{*}$, carries the decisive local cue, while the other prompt is comparatively generic. Starting from a fully explicit interaction sentence, we progressively remove the decisive phrase to obtain $\{L0,\dots,L4\}$: $L0$ keeps the full description, whereas $L1$--$L4$ increasingly weaken the interaction-side cue until only a coarse scene remains. Person-level prompts stay fixed. A focused example is:

\begin{tcolorbox}[title=Focused Five-Level Degradation Example, left=1mm,right=1mm,boxsep=1mm,fontupper=\ttfamily\footnotesize]
 P1: One person gives a deep bow.\\
 P2: One person stands facing the other person.\\
 L0: Two people meet and one person gives a deep bow.\\
 L1: Two people meet and one person bows.\\
 L2: Two people greet each other politely.\\
 L3: Two people meet face to face.\\
 L4: Two people stand facing each other.
\end{tcolorbox}

For the broader InterHuman-derived subset in Table~\ref{tab:main_comparison}, we use the same fixed-person-caption principle. Since the standard full benchmark serves as L0, the subset starts from $L1$: a mildly weakened interaction summary that preserves the event type but removes role, object, or execution detail. Levels $L2$--$L4$ use increasingly generic templates. Person-level captions remain action-rich for both persons. One subset-style example is:

\begin{tcolorbox}[title=InterHuman-Derived Degradation Example, left=1mm,right=1mm,boxsep=1mm,fontupper=\ttfamily\footnotesize]
 P1: One person tosses an object.\\
 P2: One person reaches out to catch the object.\\
 L0 (original): The first one tosses an object to the second one.\\
 L1: One person passes something to another person.\\
 L2: Two people exchange something.\\
 L3: Two people perform a shared interaction.\\
 L4: Two people interact with each other.
\end{tcolorbox} 

In both settings, person-level prompts remain fixed while only interaction text is weakened, isolating how much interaction-side text supports the cue.
The two versions serve different roles. The focused benchmark uses a small set of controlled cue families so that Cue Evidence can directly track whether the intended local motion survives. The InterHuman-derived subset sacrifices this tight cue control for scale: it keeps the same degradation principle over 100 prompt groups and reports the standard Alignment metrics used in the main comparison.

\subsubsection{Prompt-Relation Sweep}
The degradation benchmark tests \textbf{missing} information. As a focused supplemental probe of \textbf{conflicting} information, we vary semantic agreement between the interaction sentence and the two person-level prompts:
\begin{tcolorbox}[left=1mm,right=1mm,boxsep=1mm,boxrule=0.4pt,fontupper=\footnotesize]
\begin{tabularx}{\linewidth}{@{}p{0.25\linewidth} p{0.11\linewidth} X@{}}
Regime & Abbr. & Description \\\hline
Strong agreement & SA & All three prompts describe the same action consistently. \\
Weak agreement & WA & Interaction text is vague but compatible with person-level prompts. \\
Weak conflict & WC & Interaction text implies a mildly different action than one person's prompt. \\
Strong conflict & SC & Interaction text explicitly contradicts one person's prompt. \\
\end{tabularx}
\end{tcolorbox}
For each regime, we generate three prompt groups and sample four stochastic generations per prompt. Compatible and conflicting prompts require different metrics: SA/WA use \textbf{Overall Alignment}, while WC/SC use \textbf{Conflict Arbitration Score} (CAS) because maximizing both incompatible sources can reward ambiguous compromises. Let $m_{\mathrm{int}}$ and $m_{\mathrm{ind}}$ be evaluator margins, converted to $E_{\mathrm{int}}=\sigma(m_{\mathrm{int}}/\tau)$ and $E_{\mathrm{ind}}=\sigma(m_{\mathrm{ind}}/\tau)$ with $\tau=0.5$. We define
\begin{align}
\mathrm{CAS}
= \max(E_{\mathrm{int}},E_{\mathrm{ind}})
\left(0.5 + 0.5 \left|E_{\mathrm{int}}-E_{\mathrm{ind}}\right|\right).
\end{align}
CAS rewards clear satisfaction of one semantic source over indecisive averaging.

\subsection{Training Procedure}

Training has two stages. Stage 1 pretrains one IB encoder per branch with Equation~\ref{eq:IB}; the lightweight decoder is then discarded. Stage 2 freezes the diffusion backbones and IB encoders and trains only mixer-side modules.

The mixed motion has no direct ground-truth target because it is a new composition of frozen branches. We follow MixerMDM \cite{mixermdm2025} and train the mixer with adversarial supervision \cite{gan2014}: one discriminator judges each person's motion against the individual branch, and another judges joint motion against the interaction branch. The balance regularizer $\Omega_{\mathrm{balance}}=\left(\mathrm{mean}(w)-0.5\right)^2$ discourages always selecting one branch; we set $\lambda_i=\lambda_I=1$ and $\eta=0.01$. Appendix~\ref{app:training} gives pseudocode for both training stages.

\section{Experiments}

\subsection{Experiment Setup}

Cue-aware analyses test whether weak or mismatched interaction text makes the raw-feature mixer lose person-level details. Standard and external benchmarks test whether the intervention remains useful outside this setting. Ablations test whether gains come from bottlenecked mixing rather than incidental pipeline changes.

\paragraph{Datasets}
We use \textbf{InterHuman} for paired interaction motions \cite{intergen2024} and \textbf{HumanML3D} for the single-person protocol \cite{humanml3d2022}. We additionally evaluate generalization on \textbf{Inter-X} and \textbf{KIT-ML}, with all motions converted to a unified evaluation format.

\paragraph{Baselines}
We use \textbf{MixerMDM} \cite{mixermdm2025} as the primary baseline because IB-Mixer keeps the same diffusion branches and changes only the mixing pathway.

\paragraph{Metrics}
\label{paregraph:Metrics}
We use alignment metrics and cue-aware diagnostics.

\textbf{Alignment.} Following MixerMDM \cite{mixermdm2025}, held-out prompts generate motions and the evaluator performs text-to-motion retrieval within each batch. Let $\hat{\mathbf{m}}$ denote a generated motion, and let $\mathcal{E}_{\mathrm{int}}$ and $\mathcal{E}_{\mathrm{ind}}$ denote the interaction and individual evaluators. We define
\begin{align}
\mathrm{Align}_{\mathrm{int}} &= \mathrm{RPrec}^{(3)}_{\mathrm{int}}, \nonumber\\
\mathrm{Align}_{\mathrm{ind}} &= \mathrm{RPrec}^{(3)}_{\mathrm{ind}},
\end{align}
as \textbf{Interaction Alignment} and \textbf{Individual Alignment}; \textbf{Overall Alignment} is their harmonic mean.

For the five-level prompt-degradation benchmark, only one person carries the decisive local cue. We annotate that person as $p^{*}$ and use the individual evaluator as a continuous cue-retention probe. For each prompt family $f$, we compute an L0 anchor $\mathbf{a}_{f}^{+}$ from fully specified samples and use other cue-family anchors as negatives $\mathcal{A}_{f}^{-}$. For level $l$, we encode $p^{*}$'s motion as $\mathbf{e}_{l}$ and measure \textbf{Cue Evidence},
\begin{align}
\mathrm{CE}_{l}
= \sigma\!\left(
\frac{
\cos(\mathbf{e}_{l},\mathbf{a}_{f}^{+})
- \mathrm{LME}_{\mathbf{a}\in\mathcal{A}_{f}^{-}}
\cos(\mathbf{e}_{l},\mathbf{a})
}{\tau}
\right).
\end{align}
Here $\mathrm{LME}$ is a log-mean-exp soft negative. The score asks whether $p^{*}$ remains closer to the intended cue than to competing cue anchors. We summarize L1--L4 with $\mathrm{AUC}_{L1+}$.

\begin{table}[!htb]
\centering
\caption{Main comparison under weak interaction text. L0 is the standard full InterHuman/HumanML3D reference; L1--L4 use 100 InterHuman-derived prompt groups with progressively weakened interaction text and fixed action-rich person captions. The pooled L1--L4 row aggregates 400 level prompts before computing Overall Alignment.}
\label{tab:main_comparison}
\small
\setlength{\tabcolsep}{3pt}
\fitwidth{
\begin{tabular}{lcccccccc}
\hline
Level & Samples & \multicolumn{2}{c}{Interaction Align. $\uparrow$} & \multicolumn{2}{c}{Individual Align. $\uparrow$} & \multicolumn{2}{c}{Overall Align. $\uparrow$} & Gain \\
\cline{3-8}
 & & MixerMDM & IB-Mixer & MixerMDM & IB-Mixer & MixerMDM & IB-Mixer & Overall \\
\hline
L0 & full & 0.406 & \textbf{0.450} & \textbf{0.286} & 0.284 & 0.335 & \textbf{0.348} & +3.9\% \\
L1 & 100 & 0.390 & \textbf{0.450} & 0.415 & \textbf{0.465} & 0.402 & \textbf{0.457} & +13.7\% \\
L2 & 100 & 0.060 & \textbf{0.100} & 0.375 & \textbf{0.510} & 0.103 & \textbf{0.167} & +61.6\% \\
L3 & 100 & 0.060 & \textbf{0.110} & 0.370 & \textbf{0.520} & 0.103 & \textbf{0.182} & +75.9\% \\
L4 & 100 & 0.070 & \textbf{0.120} & 0.405 & \textbf{0.530} & 0.119 & \textbf{0.196} & +63.9\% \\
\hline
L1--L4 & 400 & 0.145 & \textbf{0.195} & 0.391 & \textbf{0.506} & 0.212 & \textbf{0.282} & \textbf{+33.1\%} \\
\hline
\end{tabular}
}
\end{table}

\begin{table}[!htb]
\centering
\caption{External comparison on Inter-X\cite{interx2024} and KIT-ML\cite{KITML2016}. We report Interaction Alignment on Inter-X and Individual Alignment on KIT-ML, following their annotation scopes, and compute Overall Alignment as their harmonic mean.}
\label{tab:external_transfer}
\small
\setlength{\tabcolsep}{3pt}
\fitwidth{
\begin{tabular}{lccc}
\hline
Method & Int. Align. $\uparrow$ & Ind. Align. $\uparrow$ & Overall Align. $\uparrow$ \\
\hline
MixerMDM & 0.333 & 0.323 & 0.328 \\
IB-Mixer (ours) & 0.354 & 0.333 & \textbf{0.343} \\
\hline
Improvement & -- & -- & \textbf{+4.6\%} \\
\hline
\end{tabular}
}
\end{table}

\paragraph{Implementation Details}
The generator follows MixerMDM \cite{mixermdm2025}: $4$ transformer layers, $8$ heads, latent width $512$, and feed-forward width $1024$; the two discriminators use $2$ layers, $4$ heads, latent width $256$, and feed-forward width $512$. Diffusion uses $1000$ steps, DDIM50 sampling, and classifier-free guidance weight $3.5$ \cite{improvedddpm2021,ddim2021,cfg2022}. Unless stated otherwise, we report the motion-space variant. IB-Mixer adds $2.37$M inference parameters and increases DDIM50 latency from $4.18$s to $4.56$s (+$8.9$\%) on one RTX 4090.

\subsection{Main Results under Weak Interaction}

We first evaluate the target setting: interaction text becomes weak while person-level captions still contain concrete motion evidence. The standard full benchmark is included as L0 to show that general aggregate performance is not sacrificed.

Table~\ref{tab:main_comparison} reports the level-wise comparison. On L0, IB-Mixer improves Overall Alignment from $0.335$ to $0.348$. Under weak interaction text, the advantage is larger: pooling the 400 prompts from L1--L4, Individual Alignment rises from $0.391$ to $0.506$ (+29.4\%) and Overall Alignment from $0.212$ to $0.282$ (+33.1\%). The strongest gains appear when the interaction sentence is highly generic, where a raw-feature mixer is most likely to overlook person-level details.

On Inter-X/KIT-ML (Table~\ref{tab:external_transfer}), IB-Mixer improves Overall Alignment from $0.328$ to $0.343$ (+4.6\%).

\subsection{Cue-Aware Prompt Sensitivity Analysis}

\begin{figure}[!htb]
\centering
\includegraphics[width=.88\linewidth,height=.32\textheight,keepaspectratio]{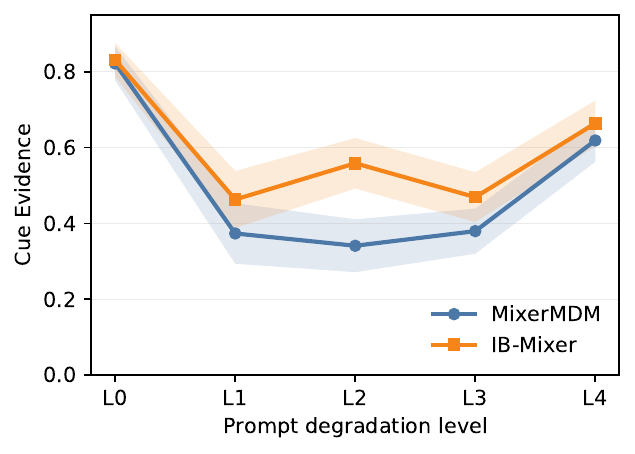}
\caption{Five-Level Prompt-Degradation Benchmark. Interaction text is progressively weakened from L0 to L4 while the cue-bearing person's prompt remains fixed. Curves show Cue Evidence over three prompt groups with 24 samples per level; bands denote standard error.}
\label{fig:cue_retention_l0_l4}
\end{figure}

We next analyze the same phenomenon at a focused cue level: the interaction sentence is short or underspecified, while one person's prompt still contains a decisive local cue. Figure~\ref{fig:cue_retention_l0_l4} isolates cue retention in a controlled setting; Table~\ref{tab:main_comparison} validates the trend on 100 InterHuman-derived prompt groups.

Figure~\ref{fig:cue_retention_l0_l4} summarizes the Five-Level Prompt-Degradation Benchmark. L0 is fully specified, while L1--L4 simulate prompts where interaction text becomes shorter but the individual prompt still carries the cue. The trajectory is not strictly monotonic because two effects interact: as interaction text first loses decisive details, an interaction-biased mixer can still follow the global prompt and overlook the person-level cue; when interaction text becomes very sparse, it provides less competing evidence and the model can shift back to the individual prompt. Across all levels, IB-Mixer remains above MixerMDM. Aggregating L1--L4, IB-Mixer improves Cue Evidence $\mathrm{AUC}_{L1+}$ from $0.428$ to $0.539$ (+25.8\%).

Table~\ref{tab:main_comparison} follows the same direction. IB-Mixer is already better at L1, and the gap widens at L2--L4 where interaction text provides less specific guidance. Since generic L2--L4 templates remove most interaction-side action evidence, the Individual and Overall Alignment values are especially informative for judging cue preservation.

\begin{table}[!htb]
\centering
\caption{Prompt-relation sweep. SA/WA use Overall Alignment for compatible prompts; WC/SC use Conflict Arbitration Score (CAS) for inconsistent prompt sources.}
\label{tab:exp_prompt_relations}
\small
\setlength{\tabcolsep}{3pt}
\fitwidth{
\begin{tabular}{llccc}
\hline
Regime & Metric & MixerMDM & IB-Mixer & Gain \\
\hline
SA & Overall Align. & 0.455 & \textbf{0.478} & +5.2\% \\
WA & Overall Align. & 0.343 & \textbf{0.389} & +13.3\% \\
WC & CAS & 0.287 & \textbf{0.345} & +20.3\% \\
SC & CAS & 0.215 & \textbf{0.257} & +19.5\% \\
\hline
\end{tabular}
}
\end{table}

As a supplemental prompt-level probe of Figure~\ref{fig:cue_retention_l0_l4}, Table~\ref{tab:exp_prompt_relations} separates compatible missing-detail cases from explicit conflict cases. IB-Mixer improves joint satisfaction in compatible regimes, especially weak agreement, and achieves higher arbitration scores in conflict regimes, suggesting clearer commitment to one semantic source instead of averaged motion over incompatible descriptions.
This probe complements the five-level benchmark by testing a distinct failure mode. Missing interaction details ask whether the model can recover a cue from person-level text; conflicting prompts ask whether the model avoids a semantically muddled compromise when the two sources cannot both be fully satisfied. The consistent gains in both cases indicate that the bottlenecked mixer improves arbitration behavior across both missing-detail and conflict settings.

\subsection{Branch-Separation Mechanism Probe}

To connect the cue-retention behavior with the internal mixing mechanism, we measure branch separation before final composition. Let $\mathbf{u}^{\mathrm{ind}}_l$ and $\mathbf{u}^{\mathrm{int}}_l$ denote evaluator embeddings of the pre-final individual and interaction candidates at degradation level $l$, and let $\mathbf{t}^{*}$ denote the cue-bearing text embedding. We define the \emph{Disentangle Score} as
\begin{align}
\mathrm{DS}_{l} =
\cos(\mathbf{u}^{\mathrm{ind}}_l, \mathbf{t}^{*}) -
\cos(\mathbf{u}^{\mathrm{int}}_l, \mathbf{t}^{*}).
\end{align}
A larger value indicates that the decisive cue remains more localized in the individual branch rather than being absorbed by the interaction branch.

\begin{figure}[!htb]
\centering
\includegraphics[width=.88\linewidth,height=.32\textheight,keepaspectratio]{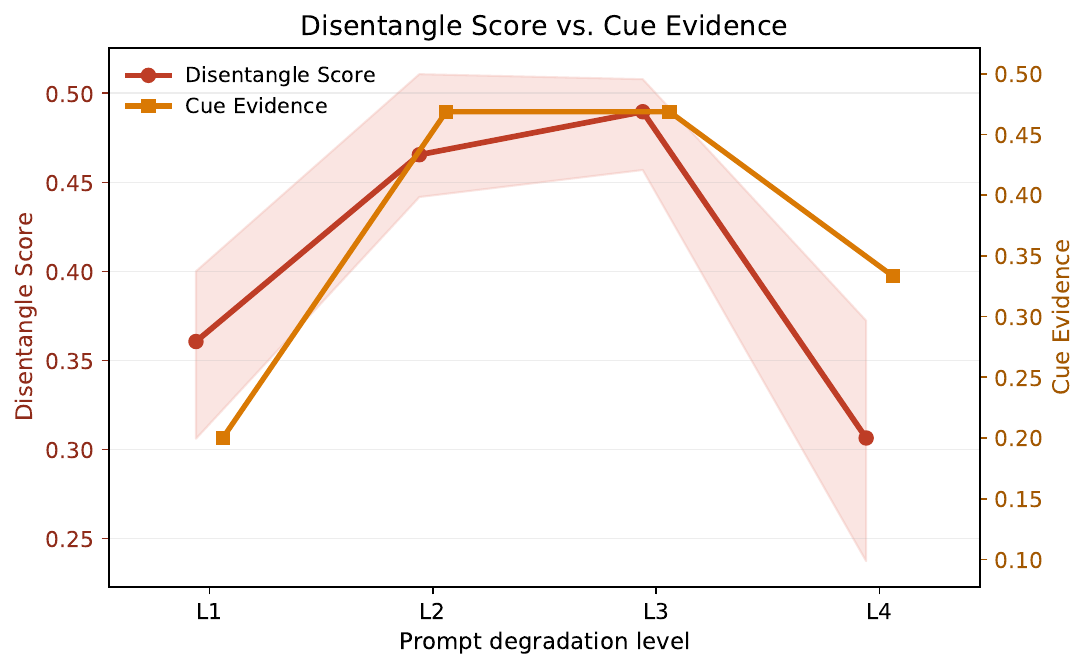}
\caption{Correlation between Disentangle Score and Cue Evidence. The red curve shows the mean Disentangle Score over 9 branch probes, and the shaded band indicates the interquartile range. The yellow curve shows family-mean Cue Evidence over the same degradation levels. Across L1--L4, the two curves follow a similar rise-and-fall pattern and achieve $r=0.762$.}
\label{fig:mechanism_bridge}
\end{figure}

Figure~\ref{fig:mechanism_bridge} shows that Disentangle Score and Cue Evidence follow the same level-wise trend. Their positive correlation suggests that stronger branch separation coincides with better cue preservation under underspecified interaction text, supporting the intended role of the bottlenecked mixer. Together with the 100-prompt benchmark in Table~\ref{tab:main_comparison}, this mechanism diagnostic visualizes how bottlenecked branch separation can translate into stronger final cue preservation during denoising-time composition.

\subsection{Case Study}

\begin{figure}[!htb]
    \centering
    \includegraphics[width=\linewidth,height=.38\textheight,keepaspectratio]{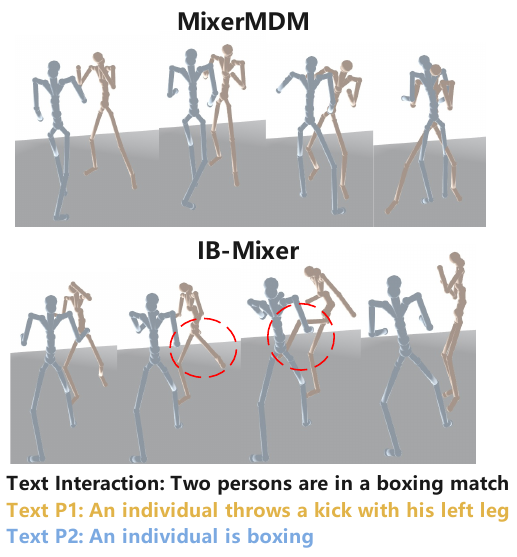}
    \caption{Qualitative kick-deletion example. Under an underspecified interaction prompt, the MixerMDM sample collapses toward generic boxing, while the IB-Mixer sample preserves a visible kicking cue on the correct person.}
    \label{fig:comparison_vis}
\end{figure}

We also analyze the same mode qualitatively. Starting from the canonical boxing prompt used by MixerMDM \cite{mixermdm2025}, we remove the kick phrase from the interaction sentence while keeping person-specific prompts unchanged. Figure~\ref{fig:comparison_vis} shows the resulting failure mode: a model that over-relies on the global interaction sentence collapses to generic boxing, whereas IB-Mixer preserves the local kicking cue on the correct person.
This example is deliberately aligned with the benchmark construction: the interaction text remains plausible but no longer carries the decisive local action, so the only reliable source for the kick is the person-level caption. The visualization therefore gives a concrete motion-level counterpart to the quantitative cue-retention and branch-separation analyses.

\begin{table}[!htb]
\centering
\caption{Ablation of bottleneck dimension $d$, compression strength $\beta$, and mixing stage $K$. The lower block shows degraded settings: overly early mixing, overly aggressive compression, and decoder-based reconstruction.}
\label{tab:ablation_summary}
\small
\fitwidth{
\begin{tabular}{|c|c|c|c|c|c|}
\hline
\textbf{$d$} & \textbf{$\beta$} & \textbf{$K$} & \textbf{Interaction Align. $\uparrow$} & \textbf{Individual Align. $\uparrow$} & \textbf{Overall Align. $\uparrow$} \\
\hline
\multicolumn{6}{|l|}{\textbf{Primary search space: full ablation for best model selection}} \\
\hline
\multirow{8}{*}{128} & \multirow{4}{*}{$10^{-4}$} & 30  & 0.302   & 0.297 & 0.300 \\
\cline{3-6}
 &  & 40  & 0.298   & 0.203 & 0.241 \\
\cline{3-6}
 &  & 100 & 0.414   & 0.284 & \textbf{0.337} \\
\cline{3-6}
 &  & 200 & 0.328   & 0.270 & 0.296 \\
\cline{2-6}
 & \multirow{4}{*}{$10^{-3}$} & 30  & 0.194   & 0.257 & 0.221 \\
\cline{3-6}
 &  & 40  & 0.196   & 0.216 & 0.206 \\
\cline{3-6}
 &  & 100 & 0.148   & 0.270 & 0.191 \\
\cline{3-6}
 &  & 200 & 0.197   & 0.257 & 0.223 \\
\hline
\multirow{8}{*}{256} & \multirow{4}{*}{$10^{-4}$} & 30  & 0.273   & 0.243 & 0.257 \\
\cline{3-6}
 &  & 40  & 0.117   & 0.216 & 0.152 \\
\cline{3-6}
 &  & 100 & 0.196   & 0.324 & 0.245 \\
\cline{3-6}
 &  & 200 & 0.155   & 0.230 & 0.185 \\
\cline{2-6}
 & \multirow{4}{*}{$10^{-3}$} & 30  & 0.450 & 0.284 & \textbf{0.348} \\
\cline{3-6}
 &  & 40  & 0.271 & 0.365 & 0.311 \\
\cline{3-6}
 &  & 100 & 0.272 & 0.246 & 0.258 \\
\cline{3-6}
 &  & 200 & 0.330 & 0.236 & 0.275 \\
\hline
\multicolumn{6}{|l|}{\textbf{Degraded settings: alternative compression, timing and reconstruction choices}} \\
\hline
256 & $10^{-4}$ & 500 & 0.161 & 0.230 & 0.190 \\
\hline
64  & $10^{-3}$ & 30 & 0.317 & 0.176 & 0.226 \\
\hline
32  & $10^{-3}$ & 30 & 0.115 & 0.216 & 0.150 \\
\hline
128 & $10^{-3}$ & 30 (decoder) & 0.113 & 0.230 & 0.151 \\
\hline
\end{tabular}

}
\end{table}

\subsection{Ablation Studies}

We next analyze which design choices drive the gains. If the bottleneck is the useful mechanism, moderate compression and motion-space mixing should help, whereas overly aggressive compression or forced reconstruction through the bottleneck should hurt.

\paragraph{Latent dimensionality and compression strength}
We vary the bottleneck dimension $d$ and compression strength $\beta$ to test whether compression removes nuisance variation or destroys motion semantics.

\paragraph{Mixing pathway}
We compare the decoder and motion-space variants to determine whether IB should regularize only the weight prediction or also become the reconstruction space.

\paragraph{Mixing schedule}
We analyze the effect of the mixing stage parameter $K$, which determines when IB-based mixing becomes active during denoising.

Table~\ref{tab:ablation_summary} shows three trends. First, \textbf{moderate} bottlenecks are beneficial: the strongest rows use $d=128,\beta=10^{-4}$ or $d=256,\beta=10^{-3}$, while $d=64$ and especially $d=32$ lose substantial Overall Alignment. IB helps when it suppresses redundant variation but hurts when too narrow to preserve motion semantics.

Second, the mixer should intervene after denoisers form a usable motion hypothesis: moderate $K$ works best, while $K=500$ is clearly worse.

Third, motion-space mixing is more reliable than the decoder branch; reconstructing motion from a mixed bottleneck makes composition unstable. Appendix~\ref{app:failure} illustrates the resulting artifacts.

\section{Conclusion}
IB-Mixer uses compact, text-aware motion features to select blending weights for two frozen diffusion models. On the 100-group InterHuman prompt suite, preserving the individual captions while weakening the interaction description widens the gap between IB-Mixer and MixerMDM. Across the four weakened levels, Overall Alignment increases from 0.212 to 0.282. The corresponding change on the full benchmark is smaller, from 0.335 to 0.348.

The cue-deletion example and the controlled cue families show where this difference matters: a local action can survive even when it disappears from the shared caption. The branch-separation analysis provides a descriptive association across four degradation levels. It leaves open how well these diagnostics predict cue retention for other actions or user-written prompts.

The method adds 2.37 million inference parameters and increases DDIM50 sampling time from 4.18 to 4.56 s on an RTX 4090. These costs accompany the reported gains in text--motion alignment.

\clearpage
\appendix
\section{Additional IB-VAE Diagnostics}

IB-Mixer relies on two pretrained IB-VAE encoders, one for the individual-motion stream and one for the interaction-motion stream. We use archived pilot sweeps to verify that these bottleneck encoders learn stable compressed representations before they are used by the final mixer.

\begin{figure}[!htb]
    \centering
    \includegraphics[width=0.92\textwidth]{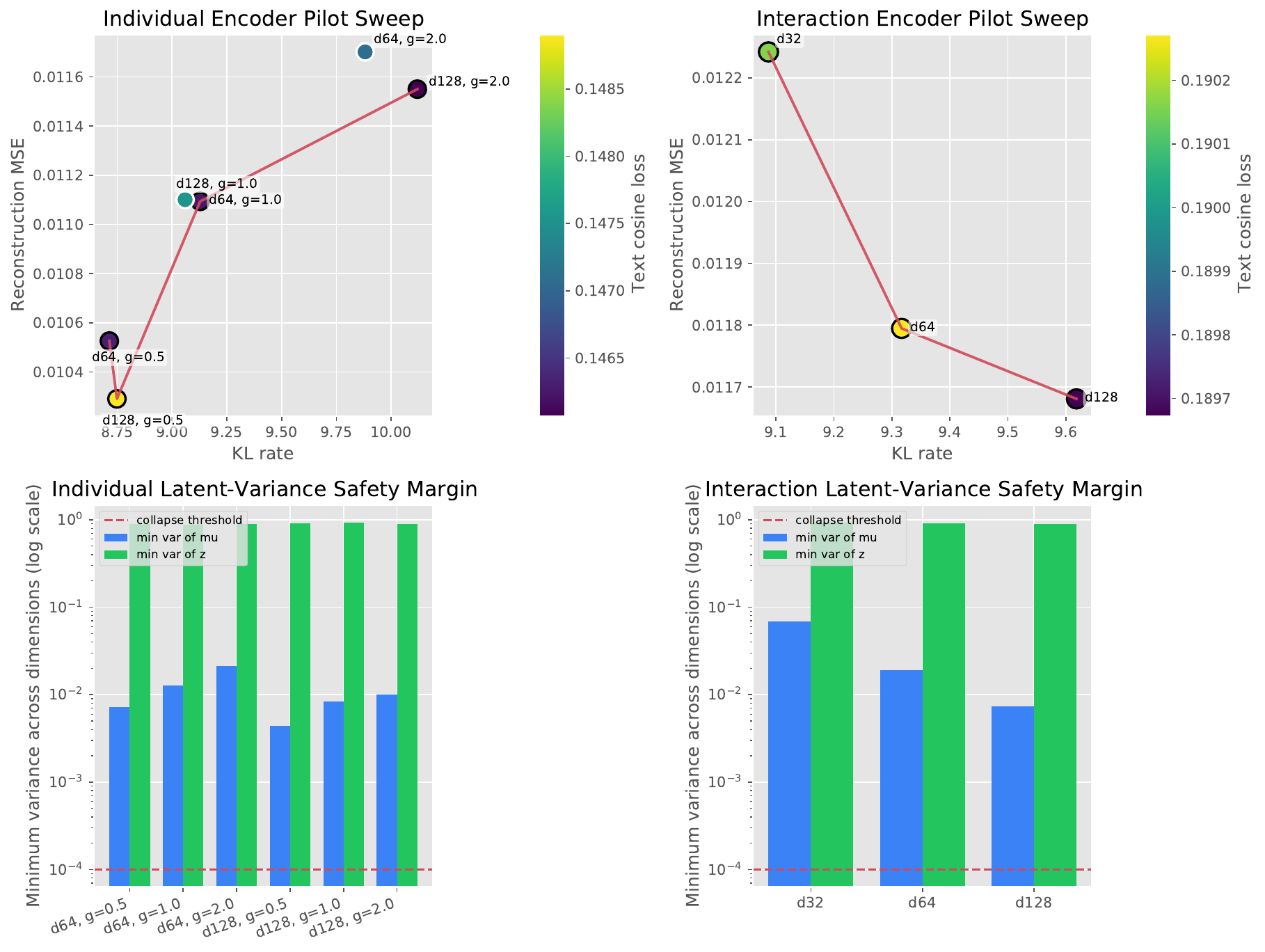}
    \caption{Archived IB-VAE pilot sweeps used to validate encoder stability and guide parameter selection. Top row: trade-offs between KL rate and reconstruction MSE for the individual and interaction streams; point color denotes text cosine loss. Bottom row: minimum latent variance across dimensions for $\mu$ and sampled $z$ on a log scale. The bottlenecked encoders remain in a stable operating range while varying compression strength.}
    \label{fig:supp-ibvae-diagnostics}
\end{figure}

Figure~\ref{fig:supp-ibvae-diagnostics} summarizes the sweep behavior. The top row plots each archived encoder setting by KL rate and reconstruction MSE, with text cosine loss shown by color. The bottom row reports the minimum latent variance across dimensions for both the deterministic mean code $\mu$ and the sampled latent $z$. Across the tested settings, the encoders move along a smooth compression--fidelity frontier while maintaining non-collapsed latent codes.

Table~\ref{tab:supp-ibvae-stats} gives the corresponding numerical ranges. The reconstruction and text-alignment losses remain compact across the selected settings, which supports using the bottleneck as a decision-space regularizer for composition rather than as a standalone motion generator.

\begin{table}[!htb]
\centering
\caption{Summary of archived IB-VAE sweeps.}
\label{tab:supp-ibvae-stats}
\small\fitwidth{\begin{tabular}{lcccc}
\toprule
Stream & Tested settings & Recon. MSE range & KL rate range & Text loss range \\
\midrule
Individual & $d \in \{64,128\}$, $\gamma \in \{0.5,1.0,2.0\}$ & 0.0103--0.0117 & 8.71--10.12 & 0.1461--0.1489 \\
Interaction & $d \in \{32,64,128\}$, $\gamma = 1.0$ & 0.0117--0.0122 & 9.09--9.62 & 0.1897--0.1903 \\
\bottomrule
\end{tabular}}
\end{table}

\section{Training Algorithms and Objectives}\label{app:training}

Training has two stages. Stage~1 trains the bottleneck encoders independently using frozen branch prediction streams and CLIP text embeddings~\cite{clip2021}. The lightweight decoder in this stage is only a pretraining head: it encourages the latent to preserve motion evidence, and is discarded after convergence.

\begin{algorithm}[!htb]
\small
\caption{Stage 1: IB Encoder Pretraining}
\label{alg:supp-encoder-training}
\begin{algorithmic}[1]
\Require frozen branch prediction stream $x$, text embedding $c$
\Ensure pretrained bottleneck encoder $B$
\State Initialize encoder parameters $\theta_B$ and lightweight decoder parameters $\theta_D$
\For{each minibatch $(x,c)$}
    \State $(\mu, \log \sigma^2) \gets B(x)$
    \State $\epsilon \sim \mathcal{N}(0,I)$
    \State $z \gets \mu + \exp(0.5 \log \sigma^2) \odot \epsilon$
    \State $\hat{x} \gets D(z)$
    \State Compute $L_{\mathrm{recon}}(\hat{x},x)$, $L_{\mathrm{KL}}$, and $L_{\mathrm{text}}(z,c)$
    \State $L \gets L_{\mathrm{recon}} + \beta L_{\mathrm{KL}} + \gamma L_{\mathrm{text}}$
    \State $(\theta_B,\theta_D) \gets \mathrm{AdamW}\!\left((\theta_B,\theta_D), \nabla_{\theta_B,\theta_D} L\right)$
\EndFor
\State Discard decoder $D$ after convergence and keep only encoder $B$
\Statex \textit{Implementation details:} hidden width $512$, CLIP text embedding dimension $768$, batch size $64$, $200$ epochs, learning rate $10^{-4}$.
\end{algorithmic}
\end{algorithm}

Stage~2 freezes the two diffusion backbones and the pretrained IB encoders. The mixer then predicts composition weights from bottlenecked branch evidence, while adversarial supervision keeps the mixed output aligned with both person-level and interaction-level textual conditions.

\begin{algorithm}[!htb]
\small
\caption{Stage 2: IB-Guided Adversarial Mixer Training}
\label{alg:supp-mixer-training}
\begin{algorithmic}[1]
\Require frozen diffusion backbones $M_1,M_2$, pretrained encoders $B_1,B_2$
\Ensure trained IB-Mixer
\State Freeze $M_1,M_2,B_1,B_2$
\State Initialize mixer parameters $\theta_F$ and optional decoder $\theta_{D_m}$
\State Initialize discriminator parameters $\theta_{D_i}, \theta_{D_I}$
\For{each denoising-training minibatch}
    \State Obtain frozen branch predictions $\epsilon_1,\epsilon_2$ from $M_1$ and $M_2$
    \State $z_1 \gets B_1(\epsilon_1), \quad z_2 \gets B_2(\epsilon_2)$
    \State $w \gets F_{\mathrm{IB}}([z_1^{(1)};z_1^{(2)};z_2^{(1)};z_2^{(2)}])$
    \If{motion-space variant}
        \State $\hat{m} \gets w \odot \epsilon_1 + (1-w) \odot \epsilon_2$
    \Else
        \State $\hat{m} \gets D_m(w \odot z_1 + (1-w) \odot z_2)$
    \EndIf
    \State $m_{\mathrm{ind},1}^{+}, m_{\mathrm{ind},2}^{+} \gets$ person-wise outputs of the frozen individual branch
    \State $m_{\mathrm{int}}^{+} \gets$ joint output of the frozen interaction branch
    \State $m_1^{-}, m_2^{-}, m^{-} \gets$ person-wise and joint views of the mixed output $\hat{m}$
    \State $L_{D_i} \gets \frac{1}{2}\sum_{k\in\{1,2\}}\ell_D(m_{\mathrm{ind},k}^{+},m_k^{-},c_{ik})$
    \Statex \hspace{\algorithmicindent}where $\ell_D(a,b,c)=\max(0,1-D_i(a,c))+\max(0,1+D_i(b,c))$
    \State $L_{D_I} \gets \max(0,1-D_I(m_{\mathrm{int}}^{+},c_I))+\max(0,1+D_I(m^{-},c_I))$
    \State Update $\theta_{D_i},\theta_{D_I}$ with AdamW on $L_{D_i},L_{D_I}$
    \State $L_{G_i} \gets -\frac{1}{2}[D_i(m_1^{-},c_{i1}) + D_i(m_2^{-},c_{i2})]$
    \State $L_{G_I} \gets -D_I(m^{-},c_I)$
    \State $L_{\mathrm{mix}} \gets \frac{\lambda_i L_{G_i} + \lambda_I L_{G_I}}{2\lambda_i + \lambda_I} + \eta \Omega_{\mathrm{balance}}$
    \State Update $\theta_F$ and, if used, $\theta_{D_m}$ using $\nabla L_{\mathrm{mix}}$
\EndFor
\Statex \textit{Implementation details:} we use the pretrained in2IN backbones from MixerMDM. The influence transformer follows MixerMDM scale: $4$ layers, $8$ heads, width $512$, and FFN width $1024$. Optimization uses AdamW~\cite{adamw2019}, learning rate $10^{-5}$, batch size $64$, and $300$ epochs with mixed precision.
\end{algorithmic}
\end{algorithm}

\section{Datasets, Preprocessing, and Evaluation}

\subsection{Datasets}

InterHuman~\cite{intergen2024} is the main interaction dataset used in our paper. It contains 7,779 two-person interactions annotated with textual descriptions. Following MixerMDM~\cite{mixermdm2025}, we use it as the interaction-side benchmark and keep the paired person-level prompts introduced by the in2IN annotation pipeline so that the mixer receives both interaction-level and person-level textual conditions.

HumanML3D~\cite{humanml3d2022} contains 14,616 single-person motions with text descriptions. We use the preprocessed \texttt{joints\_vec} version and evaluate it under the same global motion representation family used by the interaction stream, making it compatible with the compositional setting of IB-Mixer.

Inter-X~\cite{interx2024} and KIT-ML~\cite{KITML2016} are included as auxiliary evaluation datasets. Inter-X provides additional human interaction motions and text descriptions, while KIT-ML provides single-person motion-language pairs.

\subsection{Motion Representation}

We follow the unified global motion representation used by MixerMDM~\cite{mixermdm2025}. For each person, each frame includes joint positions and velocities for $22$ joints, local joint rotations, and binary foot-contact indicators. We also use the same centering and alignment transformations: motions are placed on the floor, the initial root location is moved to the XZ-plane origin, the initial facing direction is rotated toward the positive Z axis, and global alignment is applied when two motions need to be compared in a shared frame.

\subsection{Evaluator Details}

For the standard benchmark, we follow the MixerMDM retrieval-style evaluation protocol~\cite{mixermdm2025}. InterHuman provides the interaction-oriented split, HumanML3D provides the individual-motion reference protocol, and retrieval is performed within each evaluation batch of generated samples.

The evaluator family follows the InterCLIP-style setup inherited from the original benchmark pipeline. The motion encoder is an $8$-layer, $8$-head transformer with hidden width $1024$ and feed-forward width $2048$. The text side uses frozen CLIP ViT-L/14@336px features followed by a trainable adaptor transformer. We use one checkpoint for the interaction evaluator and another checkpoint for the individual surrogate evaluator, with the same architectural template across both.

The five-level prompt-degradation benchmark and prompt-relation sweep reuse this evaluator family. In the degradation protocol, the person-level prompts remain fixed while the interaction sentence is progressively weakened. This isolates the missing-interaction-information setting studied in the main paper and keeps the cue-aware scores tied to the same evaluation backbone as the standard benchmarks.

\section{Decoder Variant Failure Case}\label{app:failure}

\begin{figure}[!htb]
    \centering
    \includegraphics[width=.8\linewidth,height=.30\textheight,keepaspectratio]{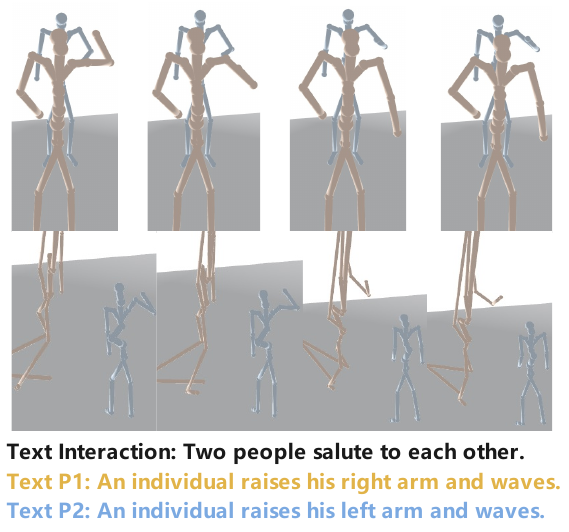}
    \caption{Motion-space versus decoder reconstruction. The upper motion is generated by $d=128, \beta=10^{-3}, K=30$ without the decoder, while the lower motion uses the decoder variant under the same setting. Although both motions include the key ``wave'' action, the decoder reconstruction introduces substantially more disorder in other body parts.}
    \label{fig:supp-negative-decoder}
\end{figure}

The main paper uses the motion-space IB variant as the final model. Figure~\ref{fig:supp-negative-decoder} shows the diagnostic decoder variant under the same hyperparameter setting. Both variants receive the same semantic cue, but reconstructing final motion from the mixed bottleneck representation introduces unnecessary motion artifacts.

This case explains why the final IB-Mixer applies bottleneck features to \emph{weight prediction} but keeps the high-dimensional branch predictions as the output space. The decoder variant asks the bottleneck to solve arbitration and reconstruction at the same time, whereas motion-space mixing uses the bottleneck for semantic decision making and preserves the pretrained experts' motion-space detail.

\clearpage
\bibliographystyle{unsrtnat}
\bibliography{references}
\end{document}